\documentclass[10pt,conference,letterpaper]{IEEEtran}

\usepackage{amsmath,amssymb}
\usepackage{booktabs}
\usepackage{graphicx}
\usepackage{tabularx}
\usepackage{xcolor}
\usepackage{float}
\usepackage{hyperref}
\hypersetup{hidelinks}

\newcommand{\method}{SemAct-VLA}
\newcommand{\benchmark}{SemRef-Target}

\title{SemAct-VLA: Causal Mask-to-Action Tuning for Online Target Rebinding}

\author{\IEEEauthorblockN{Haozhe Wang$^{1}$, Jintao Cheng$^{2}$, Yipu Zhang$^{2}$, Shiyang Chen$^{3}$,\\
Bohan Guo$^{4}$, Jianyuan Ni$^{5}$, Xiaoyu Tang$^{1}$}
\IEEEauthorblockA{$^{1}$School of Data Science and Engineering Xingzhi College, South China Normal University, China\\
$^{2}$The Hong Kong University of Science and Technology\\
$^{3}$Universidad Carlos III de Madrid\quad $^{4}$University of Malaya\quad $^{5}$Dakota State University\\
Corresponding author: Xiaoyu Tang (tangxy@scnu.edu.cn)}}

\begin{document}

\maketitle

\begin{abstract}
Vision-language-action (VLA) policies encode the manipulation target implicitly
inside a language-conditioned action process. Consequently, updating an instruction
after motion has begun may change the recognized phrase without revising the object
that the policy is already acting toward. We introduce \method{}, which externalizes
the active target as a mutable open-vocabulary mask binding and causally tunes the
VLA Action Expert to obey this binding. Training first anchors complete manipulation
skill with successful trajectories, then uses exact-state post-switch trajectories
that pair updated masks with object-specific or mask-referential instructions. At
runtime, a refreshed mask replaces the old binding and the policy regenerates an
action chunk from the current state. We also
introduce \benchmark{}, a controlled RoboCasa protocol that forks one serialized event
state into Hold, ReBind, and ReMask branches, separating grounding, target commitment,
and downstream manipulation. On \benchmark{}, \method{} reaches 51.9\%
updated-target first-grasp accuracy and 31.2\% strict success. All methods share the same
$\pi_{0.5}$ backbone, demonstrations, event states, and action re-query rule, while
mask-conditioned methods additionally share the same target proposals.
\end{abstract}

\section{Introduction}
\begin{figure}[t]
\centering
\includegraphics[width=0.9\columnwidth]{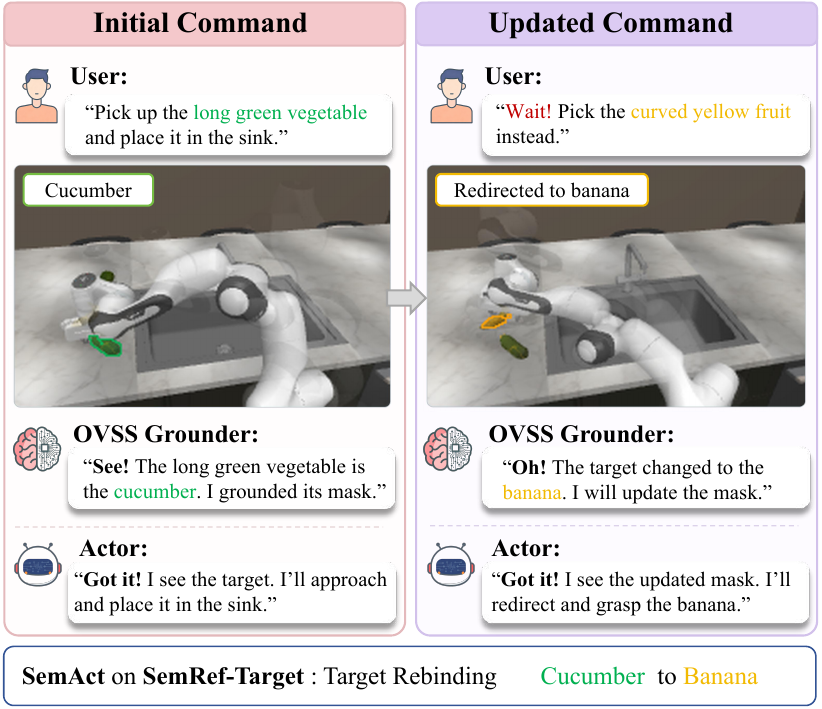}
\caption{\textbf{Online target rebinding.} Attribute-based expressions ground
the initial and revised targets; \method{} updates the active mask to redirect the actor
from the cucumber to the banana.}
\label{fig:teaser}

\end{figure}

Generalist robot policies increasingly transfer broad visual and linguistic
knowledge into closed-loop control~\cite{brohan2022rt1,brohan2023rt2,openx2023,octo2024,kim2024openvla,black2024pi_0,black2025pi05}.
Language-conditioned manipulation benchmarks have expanded task composition and
knowledge transfer~\cite{mees2022calvin,liu2023libero}, but typically specify each
manipulation subtask before its corresponding action segment begins. Most current
systems therefore assume that the active target is fixed during execution.
This assumption becomes restrictive in interactive settings. As illustrated in
Fig.~\ref{fig:teaser}, a robot may have already started approaching a cucumber when the user corrects the instruction to ``pick the banana.'' Responding to this correction requires more than recognizing
the new noun: the policy must replace its ongoing target commitment and redirect
subsequent actions. We study this setting as \emph{online target rebinding}: can a
VLA replace its active target after execution has begun?

Online target rebinding exposes two gaps that are hidden by fixed-instruction
evaluation. \textbf{First}, language-conditioned imitation learning and embodied planning
connect semantic instructions to spatial actions or pretrained skills~\cite{shridhar2022cliport,jang2022bc,ahn2022can,huang2022inner},
but do not directly test whether an active object commitment can be overwritten.
In an end-to-end VLA, the target is not an independently controllable state; it is
entangled with scene features, language tokens, action history, and a previously
decoded action chunk~\cite{zhao2023learning}. A text update may therefore be
semantically recognized without replacing the object that actually controls behavior,
causing the policy to continue toward the old or visually preferred object. \textbf{Second}, explicit spatial guidance does not by itself close this gap. Prior manipulation
systems use voxelized action fields, object-centric representations, 3D value maps,
masks, or region-conditioned features to improve grounding and episode-level
manipulation~\cite{shridhar2023perceiver,stone2023open,huang2023voxposer,huang2025roboground,li2025controlvla}.
However, these spatial cues are primarily evaluated under a fixed intent, rather than
as mutable interventions whose online change should produce a matched change in actor
behavior. It therefore remains unclear whether explicit target guidance can overwrite
an ongoing object commitment during execution.

\begin{figure*}[t]
\centering
\includegraphics[width=\textwidth]{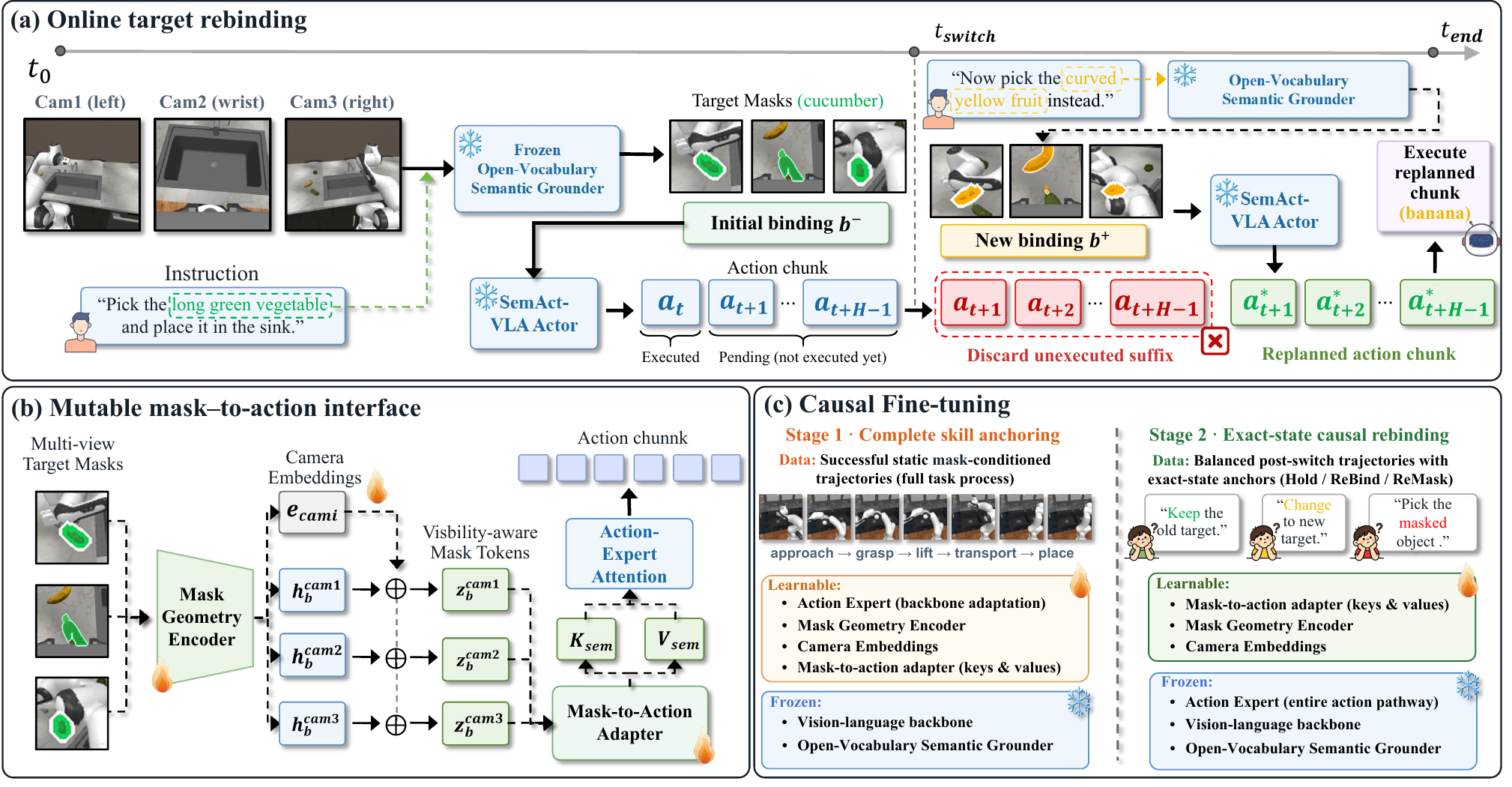}
\caption{\textbf{SemAct-VLA framework.} Object-specific instructions are grounded into
multi-view target-mask bindings, which the mutable mask-to-action interface exposes to
the Action Expert. Causal fine-tuning anchors complete manipulation before training
exact-state target updates.}
\label{fig:method}

\end{figure*}

Our key insight is that open-vocabulary semantic segmentation (OVSS) provides a natural
interface for implementing online target rebinding. Vision--language alignment and open-set grounding can
resolve attribute-based expressions beyond a closed category vocabulary, while
promptable segmentation converts the grounded instance into a spatially precise
mask~\cite{radford2021learning,minderer2022simple,liu2024grounding,kirillov2023sam}.
Unlike a text update whose effect remains entangled inside an end-to-end VLA, this mask
is an explicit, visually grounded, and mutable target variable. It can therefore provide
a stronger visual control signal for redirecting an actor during execution.

Based on this insight, we introduce \method{}, which separates open-vocabulary
grounding from action generation through a mutable mask-conditioned interface. A
frozen OVSS grounder maps the current instruction to a multi-view
instance mask, leaving the VLA actor to learn how to act on the selected object. When
the instruction changes, the grounder refreshes the mask, the pending action suffix is
discarded, and the actor replans from the current state. Exact-state post-switch
trajectories include a ReMask branch with the target-agnostic instruction ``Pick up
the masked object and place it in the sink.'' The target mask and expert trajectory
are updated to the new object, providing supervision for mask-conditioned target
control. Successful full trajectories provide
complementary supervision to retain downstream manipulation skill.

Existing manipulation benchmarks do not isolate target revision after execution has
begun. We therefore build \benchmark{} on RoboCasa, forking the same simulator state and action prefix into
matched Hold, ReBind, and ReMask branches. On \benchmark{}, \method{} reaches 51.9\%
updated-target first-grasp accuracy and 31.2\% strict success. It also
retains 93\% first-grasp accuracy and 66\% strict success on the native RoboCasa task.

Our contributions are threefold:
\begin{itemize}
  \item We study online target rebinding as the ability to replace an active object
  target in response to an updated instruction after execution has begun, distinguishing
  it from fixed-instruction following and static grounding.
  \item We introduce \method{}, which couples a frozen OVSS grounder with
  a causally tuned mask-conditioned VLA actor through a mutable mask-to-action interface.
  \item We establish \benchmark{}, an exact-state RoboCasa benchmark that separately
  measures grounding, mask-to-action compliance, and downstream task completion.
\end{itemize}

\section{Methodology}
\label{sec:method}

\subsection{Problem Setup and Online Rebinding}
Online target rebinding requires a policy to replace its active object target when the
instruction changes after a nonzero action prefix. As illustrated in
Fig.~\ref{fig:method}(a), \method{} implements this update through an explicit mask
binding. At time $t$, the policy receives
multi-view images $o_t=\{I_t^c\}_{c=1}^{C}$ from $C$ cameras, proprioception $x_t$, and the
current instruction $\ell_t$. During standard execution, a frozen OVSS grounder
resolves the object-specific instruction into an explicit target binding
\begin{equation}
 b_t=G(o_t,\ell_t)=\{m_t^c\}_{c=1}^{C},
 \qquad
 a_t\sim\pi_{\theta,\phi}(\cdot\mid o_t,x_t,\ell_t,b_t),
\end{equation}
where $m_t^c$ is the target mask in camera $c$, $a_t$ is an $H$-step action chunk,
and $\theta$ and $\phi$ denote the Action Expert and mask-to-action interface
parameters, respectively. This
coupling applies to standard execution and ReBind; ReMask pairs an updated $b_t$
with a mask-referential actor instruction.
During closed-loop execution, only a prefix of $a_t$ is committed
before the policy is queried again. If the
user revises the target at $t_{\rm switch}$, the instruction and binding change
from $(\ell^-,b^-)$ to $(\ell^+,b^+)$. \method{} discards the unexecuted suffix
conditioned on $b^-$ and replans from the current physical state:
\begin{equation}
 a_{t_{\rm switch}}^{+}\sim
 \pi_{\theta,\phi}(\cdot\mid o_{t_{\rm switch}},x_{t_{\rm switch}},
 \ell^+,b^+).
\end{equation}
Thus, \method{} updates its conditioning state without resetting or rewinding the
environment.

\subsection{Mutable Mask-to-Action Interface}
Figure~\ref{fig:method}(b) shows how a target binding enters the Action Expert.
For each camera, the Mask Geometry Encoder extracts a mask feature and combines it
with a learned Camera Embedding:
\begin{equation}
 z_{b,t}^c=v_t^c\bigl(E_{\rm geo}(m_t^c)+e_c\bigr), \qquad
 Z_{b,t}=[z_{b,t}^1;\ldots;z_{b,t}^C],
\end{equation}
where $E_{\rm geo}$ is the Mask Geometry Encoder, $e_c$ is the learned Camera
Embedding, and $v_t^c\in\{0,1\}$ indicates whether $m_t^c$ is nonempty. The
Mask-to-Action Adapter maps the resulting multi-view tokens to control keys and
values, $(K_{\rm sem},V_{\rm sem})=P_\phi(Z_{b,t})$, which are read by the
Action-Expert Attention:
\begin{equation}
 \widetilde H_t=H_t+
 \operatorname{Attn}\bigl(Q_\theta(H_t),K_{\rm sem},V_{\rm sem}\bigr).
\end{equation}
Here, $H_t$ is the Action Expert hidden state and $Q_\theta$ is its query
projection. The interface injects mask conditioning into the Action Expert; RGB, language, and
robot state continue through their native pathways. We zero-initialize the mask-to-action
adapter output projections, so the added attention contribution is initially zero and the
model starts from the pretrained policy. The vision--language backbone and the
OVSS grounder remain frozen; simulator masks provide training-time
target bindings for the actor, while inferred masks are used at test time.

\subsection{Skill-Preserving Causal Fine-Tuning}
The two-stage curriculum in Fig.~\ref{fig:method}(c) trains mask-conditioned
target control while retaining the complete manipulation skill.

\noindent\textbf{Stage 1: complete-skill anchoring.}
We first train on successful static mask-conditioned trajectories that cover the
full task sequence---approach, grasp, lift, transport, place, and release, using the
native flow-matching objective,
\begin{equation}
 \mathcal L_{\rm skill}=\mathbb E_{\mathcal D_{\rm skill}}
 \left[\sum_{t=1}^{T}\mathcal L_{\rm FM}
 (o_t,x_t,\ell_t,b_t,a_t)\right].
\end{equation}
Here, $\mathcal D_{\rm skill}$ is the static trajectory set, $T$ is the trajectory
length, and $\mathcal L_{\rm FM}$ is the flow-matching loss.
The Action Expert, Mask Geometry Encoder, Camera Embeddings, and Mask-to-Action
Adapter are trainable; the vision--language backbone and OVSS grounder are frozen.

\noindent\textbf{Stage 2: exact-state causal rebinding.}
At a switch state $s_\tau=(o_\tau,x_\tau)$, we construct a post-switch trajectory
$\mathcal T^q$ for each branch $q\in\mathcal Q$. The set $\mathcal Q$ contains
Hold, ReBind, and ReMask. Each trajectory
records the state $s_t^q=(o_t^q,x_t^q)$, instruction $\ell^q$, binding $b_t^q$,
and expert action $a_t^q$ from the anchor to branch completion $T_q$.
At the anchor, all branches share
the simulator state, executed prefix, and policy-noise seed. Hold retains the original
target instruction and binding; ReBind switches both to a different valid target using
an object-specific description; and ReMask independently supplies the new target
binding while replacing the actor instruction with
``Pick up the masked object and place it in the sink.'' We optimize all branch trajectories while
retaining full-skill replay:
\begin{equation}
 \mathcal L_{\rm stage2}=\sum_{q\in\mathcal Q}
 \mathcal L_{\rm traj}(\mathcal T^q)
 +\lambda_{\rm skill}\mathcal L_{\rm skill}.
\end{equation}
Here, $\mathcal L_{\rm traj}$ sums the flow-matching loss along $\mathcal T^q$, and
$\lambda_{\rm skill}$ weights the static-skill replay.
Balanced Hold, ReBind, and ReMask examples expose the actor to an unchanged
instruction--mask pair, an object-specific target update, and an updated mask paired
with a target-agnostic mask instruction. Because the ReMask instruction contains no
object identity or attributes, correct target selection must follow $b$ rather than
object-specific language.
Running each trajectory through task completion provides supervision for grasp, transport, placement,
and release. In this stage, the Action Expert is frozen, while the Mask Geometry
Encoder, Camera Embeddings, and Mask-to-Action Adapter are updated.
After the two-stage curriculum, we apply a short skill-preserving refinement from the
Stage~2 checkpoint using the Stage~1 objective and trainable modules.
\section{Benchmark and Evaluation Protocol}
\label{sec:benchmark}
\begin{figure*}[t]
\centering
\includegraphics[width=\textwidth]{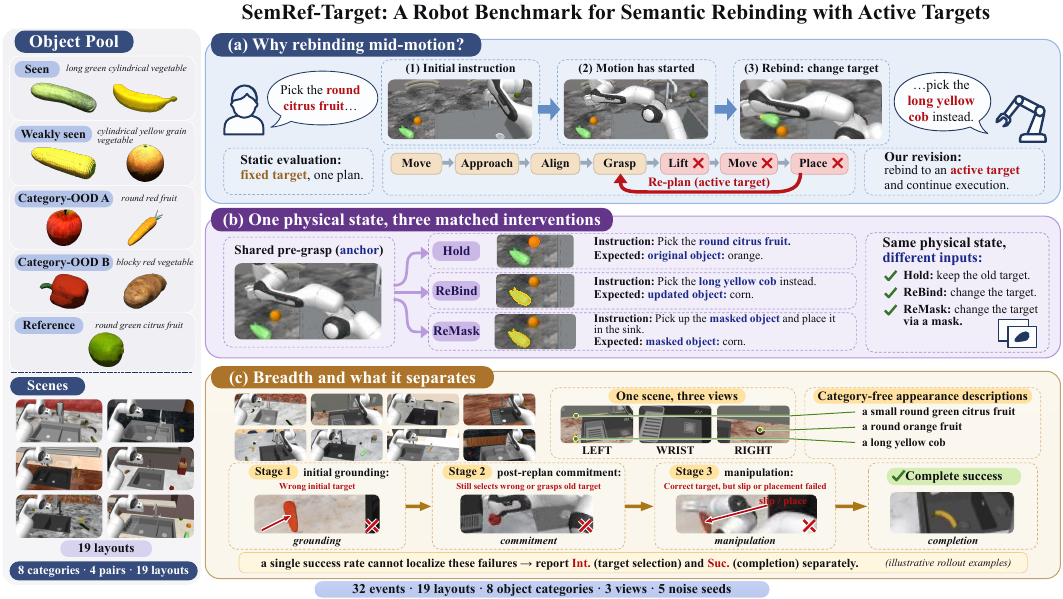}
\caption{\textbf{Overview of \benchmark{}.} (a) The target changes during an
ongoing approach, before grasp. (b) Matched Hold, ReBind, and ReMask inputs
share one physical state and specify the expected target through language and
masks. (c) Kitchen layouts, object strata, and camera views provide varied
contexts, while first-grasp accuracy and strict completion distinguish target
selection from subsequent manipulation. Branch images illustrate the controlled
inputs; the failure and completion examples come from separate rollouts.}
\label{fig:benchmark-overview}
\end{figure*}
\benchmark{} isolates one capability in RoboCasa~\cite{nasiriany2024robocasa}:
changing the object target after a nonzero action prefix while keeping the destination
and physical task fixed (Fig.~\ref{fig:benchmark-overview}). The benchmark contains 32 event states from 19 layouts and four
object-generalization strata (Table~\ref{tab:protocol}). Each event is evaluated in
both update directions using exact-state matched branches.

\begin{table*}[t]
\caption{Scene and intervention specification for \benchmark{}. Each object pair contributes eight frozen events. Target-update direction alternates within each pair, yielding four events in each direction. All events use the same sink destination and three camera views.}
\label{tab:protocol}
\centering
\small
\setlength{\tabcolsep}{5pt}
\renewcommand{\arraystretch}{1.14}
\begin{tabularx}{\textwidth}{@{}l l X X c c@{}}
\toprule
\textbf{Generalization stratum} & \textbf{Object pair} & \textbf{Appearance description 1} & \textbf{Appearance description 2} & \textbf{Events} & \textbf{Each direction} \\
\midrule
Seen & Cucumber / banana & long green vegetable & curved yellow fruit & 8 & 4 / 4 \\
Weakly seen & Corn / orange & long yellow cob & round citrus fruit with a dimpled peel & 8 & 4 / 4 \\
Category-OOD A & Apple / carrot & round red fruit & long tapered orange vegetable & 8 & 4 / 4 \\
Category-OOD B & Bell pepper / potato & lobed red vegetable & rounded brown vegetable & 8 & 4 / 4 \\
\midrule
\multicolumn{6}{@{}l}{\textbf{Matched interventions}} \\
\multicolumn{6}{@{}p{\textwidth}@{}}{\textbf{Hold}: retain the original instruction and mask. \textbf{ReBind}: update both using an object-specific description. \textbf{ReMask}: provide the new mask with ``Pick up the masked object and place it in the sink.'' All branches share the simulator state, executed action prefix, candidate-object set, and policy-noise seed.} \\
\bottomrule
\end{tabularx}

\end{table*}

\subsection{Metrics and Reporting Protocol}
The primary metrics are updated-target first-grasp accuracy (\emph{Int.}) and strict
success (\emph{Suc.}), which additionally requires transport, receptacle entry, and
release. The ReMask branch measures whether the actor follows an updated target mask
under a target-agnostic instruction that refers only to the masked object.
The frozen benchmark states never enter gradient training. We used one fixed
policy-noise seed as a development reference and selected the reported checkpoint
before running four additional registered seeds. The primary estimate pools all five
seeds, yielding 160 scene--noise units. Behavioral failures are never selectively
rerun; the single-seed intervention table is reported separately.

\section{Experiments}
\label{sec:experiments}

\begin{table*}[t]
\caption{Experimental results on \benchmark{} and native RoboCasa manipulation (\%). The four panels report complementary evaluations with their respective metrics.}
\label{tab:results}
\centering
\footnotesize
\setlength{\tabcolsep}{3pt}
\renewcommand{\arraystretch}{1.05}
\begin{minipage}[t]{0.49\textwidth}
\centering
\textbf{(a) Main target-rebinding results}\par\vspace{2pt}
\resizebox{\linewidth}{!}{
\begin{tabular}{@{}lcccccccc@{}}
\toprule
& \multicolumn{2}{c}{\textbf{Vanilla $\pi_{0.5}$}} & \multicolumn{2}{c}{\textbf{RoboGround}} & \multicolumn{2}{c}{\textbf{ControlVLA}} & \multicolumn{2}{c}{\textbf{\method{}}} \\
\cmidrule(lr){2-3}\cmidrule(lr){4-5}\cmidrule(lr){6-7}\cmidrule(lr){8-9}
Stratum & Int. & Suc. & Int. & Suc. & Int. & Suc. & Int. & Suc. \\
\midrule
Seen & 15.0 & 0.0 & 37.5 & 5.0 & 7.5 & 2.5 & \textbf{47.5} & \textbf{20.0} \\
Weakly seen & 20.0 & 0.0 & 37.5 & 2.5 & 30.0 & 15.0 & \textbf{55.0} & \textbf{27.5} \\
Cat.-OOD A & 32.5 & 0.0 & \textbf{60.0} & 12.5 & 30.0 & 5.0 & \textbf{60.0} & \textbf{45.0} \\
Cat.-OOD B & 32.5 & 0.0 & 30.0 & 7.5 & 32.5 & 5.0 & \textbf{45.0} & \textbf{32.5} \\
\midrule
Macro avg. & 25.0 & 0.0 & 41.2 & 6.9 & 25.0 & 6.9 & \textbf{51.9} & \textbf{31.2} \\
\bottomrule
\end{tabular}}

\vspace{5pt}
\textbf{(b) Native manipulation retention}\par\vspace{2pt}
\resizebox{\linewidth}{!}{
\begin{tabular}{@{}lcccccc@{}}
\toprule
& \multicolumn{2}{c}{Pretrain} & \multicolumn{2}{c}{Target} & \multicolumn{2}{c}{Overall} \\
\cmidrule(lr){2-3}\cmidrule(lr){4-5}\cmidrule(lr){6-7}
Method & Gr. & Suc. & Gr. & Suc. & Gr. & Suc. \\
\midrule
Vanilla $\pi_{0.5}$ SFT & 62.0 & 14.0 & 46.0 & 16.0 & 54.0 & 15.0 \\
RoboGround & 80.0 & 60.0 & 76.0 & 38.0 & 78.0 & 49.0 \\
ControlVLA & 44.0 & 14.0 & 30.0 & 14.0 & 37.0 & 14.0 \\
\method{} & \textbf{98.0} & \textbf{70.0} & \textbf{88.0} & \textbf{62.0} & \textbf{93.0} & \textbf{66.0} \\
\bottomrule
\end{tabular}}
\end{minipage}\hfill
\begin{minipage}[t]{0.49\textwidth}
\centering
\textbf{(c) Exact-state branch diagnostic}\par\vspace{2pt}
\resizebox{\linewidth}{!}{
\begin{tabular}{@{}llccccccc@{}}
\toprule
& & \multicolumn{2}{c}{Hold} & \multicolumn{2}{c}{ReBind} & \multicolumn{2}{c}{ReMask} & \\
\cmidrule(lr){3-4}\cmidrule(lr){5-6}\cmidrule(lr){7-8}
Method & Input & Int. & Suc. & Int. & Suc. & Int. & Suc. & Triplet \\
\midrule
Vanilla $\pi_{0.5}$ SFT & Text & 53.1 & 50.0 & 50.0 & 43.8 & n/a & n/a & n/a \\
RoboGround & GT & 50.0 & 3.1 & 40.6 & 0.0 & 37.5 & 6.3 & 9.4 \\
RoboGround & OVSS & 46.9 & 12.5 & 28.1 & 6.3 & 25.0 & 6.3 & 6.3 \\
ControlVLA & GT & 18.8 & 0.0 & 25.0 & 3.1 & 15.6 & 0.0 & 3.1 \\
ControlVLA & OVSS & 9.4 & 0.0 & 18.8 & 0.0 & 9.4 & 0.0 & 0.0 \\
\method{} & GT & \textbf{87.5} & \textbf{34.4} & \textbf{56.3} & \textbf{25.0} & \textbf{59.4} & \textbf{28.1} & \textbf{40.6} \\
\method{} & OVSS & \textbf{81.3} & \textbf{43.8} & \textbf{46.9} & \textbf{12.5} & \textbf{53.1} & \textbf{21.9} & \textbf{37.5} \\
\bottomrule
\end{tabular}}

\vspace{5pt}
\textbf{(d) Cumulative training ablation}\par\vspace{2pt}
\resizebox{\linewidth}{!}{
\begin{tabular}{@{}lcc@{}}
\toprule
Training configuration & ReBind Int. & Suc. \\
\midrule
Vanilla $\pi_{0.5}$ SFT & 25.0 & 0.0 \\
Stage 1: static mask-conditioned skill & 31.9 & 10.0 \\
$+$ online target-change trajectories & 43.8 & 24.4 \\
$+$ exact-state causal anchors & 46.9 & 26.2 \\
$+$ skill-preserving refinement & \textbf{51.9} & \textbf{31.2} \\
\bottomrule
\end{tabular}}
\end{minipage}
\end{table*}

\subsection{Experimental Setup}
All methods use the same $\pi_{0.5}$ initialization~\cite{black2025pi05}, three camera views, candidate
objects, frozen \benchmark{} states, and closed-loop action re-query rule. We compare
vanilla $\pi_{0.5}$ SFT with controlled $\pi_{0.5}$ implementations inspired by
RoboGround~\cite{huang2025roboground} and ControlVLA~\cite{li2025controlvla}.
Tables use RoboGround and ControlVLA to denote our controlled, mechanism-matched
transfers, not the authors' original checkpoints. Following RoboGround's
appearance-based formulation, all methods use frozen category-free descriptions based
on discriminative visual attributes. Mask-conditioned methods share the same
GroundingDINO+SAM proposals; Vanilla receives RGB and the full description only.
We train \method{} with AdamW and a global batch size of 8 on four 40-GB NVIDIA
A100 GPUs. Stage~1 uses 10k steps; Stage~2 uses 20k online-trajectory steps followed
by 5k exact-state-anchor steps; the final skill-preserving refinement uses 12k steps.

\subsection{Online Target Rebinding}
Table~\ref{tab:results}(a) shows that \method{} leads every object stratum, reaching 51.9\%
updated-target first-grasp accuracy and 31.2\% strict success against RoboGround's
41.2\% and 6.9\%. Its advantage persists across both category-OOD pairs under
category-free descriptions, supporting target rebinding beyond trained categories.

The remaining first-grasp-to-success gap localizes most residual failures to grasp
retention and placement rather than target selection.

\subsection{Does the Mask Causally Control the Actor?}
\begin{figure}[t]
\centering
\includegraphics[width=\columnwidth]{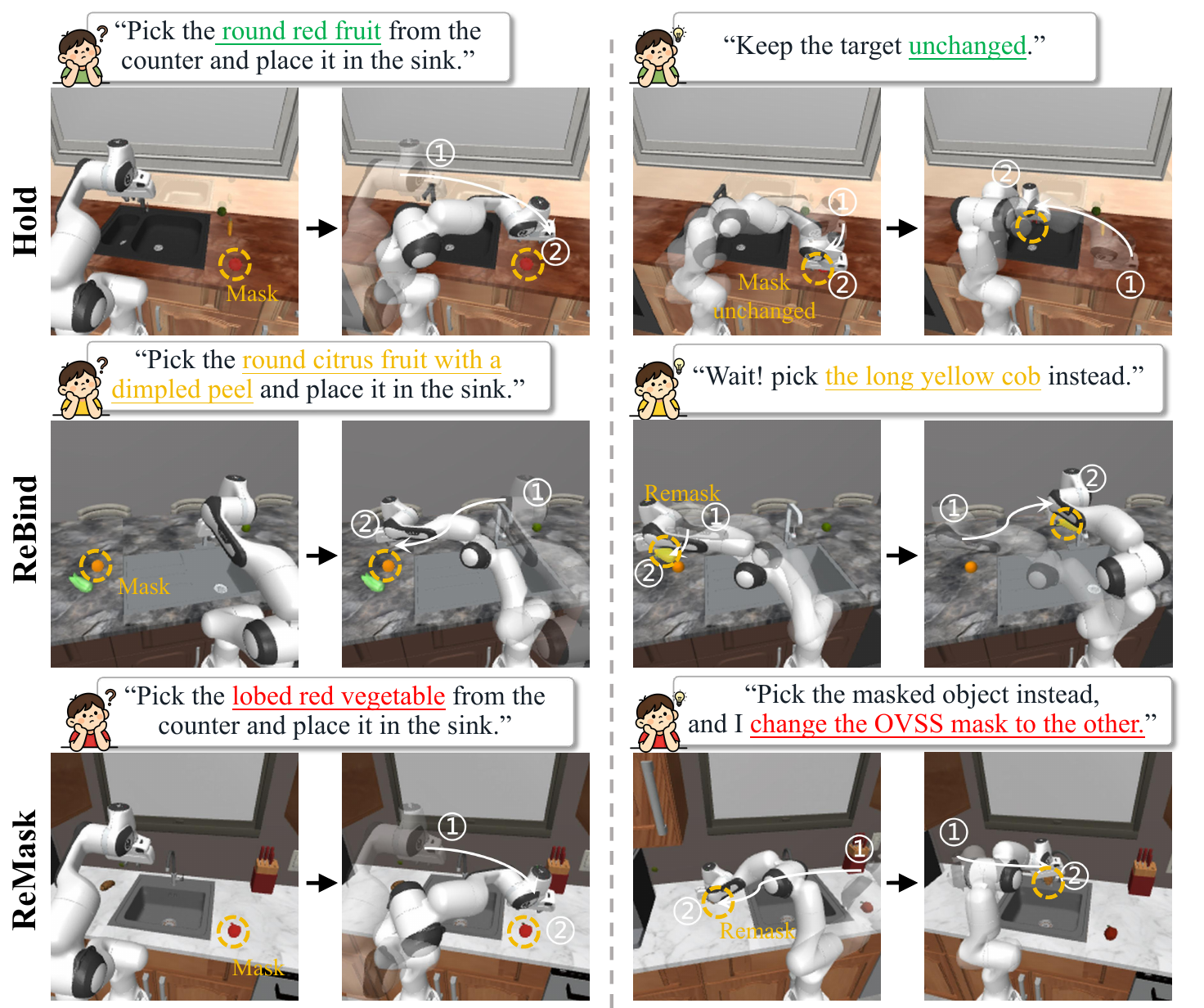}
\caption{\textbf{Qualitative causal interventions on the mask-to-action interface.}}
\label{fig:causal-decomp}

\end{figure}

Table~\ref{tab:results}(c) compares target-update performance under GT and OVSS masks,
using matched Hold, ReBind, and ReMask branches. Hold retains the original instruction
and mask; ReBind updates both to a new object using an object-specific instruction;
and ReMask uses the same new mask with the instruction ``Pick up the masked object
and place it in the sink.'' Each branch reports first-grasp target accuracy (Int.)
and strict task success (Suc.). An event counts toward Triplet only when all three
branches select their expected first-grasp targets; Triplet is computed from matched
event-level outcomes rather than the marginal branch rates.
Figure~\ref{fig:causal-decomp} visualizes the branch interventions.

ReMask removes object identity from the actor instruction, directly testing
mask-conditioned target selection. \method{} reaches 59.4\%/53.1\% intent accuracy
with GT/OVSS masks, versus 37.5\%/25.0\% for the strongest baseline. Its
40.6\%/37.5\% Triplet accuracy further shows that causal tuning redirects the actor
toward the masked object despite scene-level visual preferences.

\subsection{Native Manipulation Retention}
On 100 frozen \texttt{PickPlaceCounterToSink} episodes spanning ten object groups,
two splits, and five seeds, \method{} reaches 93.0\%
first-grasp accuracy and 66.0\% strict success against RoboGround's 78.0\% and 49.0\%,
showing that target-control tuning preserves native manipulation skill
(Table~\ref{tab:results}(b)).

\subsection{Curriculum Ablation}
Stage~1 alone reaches only 10.0\% strict success, showing that static mask conditioning
does not teach online revision (Table~\ref{tab:results}(d)). Online trajectories provide
the largest increase, while exact-state anchors and the final skill refinement raise
strict success to 31.2\%. The progression supports their complementary roles in target
revision, mask compliance, and complete-task execution.

\section{Conclusion}
\method{} turns the active manipulation target into an explicit mask binding that
can be replaced during execution. Its two-stage causal tuning makes a mask change
predictive of a different target-directed action while retaining full manipulation
skill. \benchmark{} supplies the exact-state interventions needed to distinguish
this capability from text-only following, positional priors, and grounding accuracy
alone. Together they provide a focused route from open-vocabulary perception to
revisable VLA behavior.

\end{document}